\PassOptionsToPackage{numbers,sort&compress}{natbib}
\documentclass[final,1p,times]{elsarticle}
\usepackage{etoolbox}
\patchcmd{\subsubsection}{\itshape}{\bfseries}{}{}
\patchcmd{\subsection}{\itshape}{\bfseries}{}{}

\usepackage[T1]{fontenc}
\usepackage[utf8]{inputenc}
\usepackage{textcomp}
\usepackage{amssymb}
\usepackage{amsmath}
\usepackage{amsthm}
\usepackage{booktabs}
\usepackage{bm}
\usepackage{graphicx}
\usepackage{placeins}
\usepackage{tabularx}
\usepackage{makecell}
\usepackage{array}
\usepackage{url}

\setcitestyle{numbers,sort&compress}

\newtheorem*{proposition}{Proposition}
\theoremstyle{remark}
\newtheorem*{remark}{Remark}

\journal{International Journal of Mechanical Sciences}

\begin{document}

\begin{frontmatter}

\title{Operator Thermomechanical Dissipation: A Continuous-Time Thermodynamically Closed Constitutive Neural Operator with Tetrahedral Directional Memory}

\date{December 31, 2026}

\author[1]{Wenpu Du}
\author[1]{Wenzheng Xu\corref{cor1}}
\ead{xuwznuc@163.com}

\cortext[cor1]{Corresponding author}

\affiliation[1]{organization={School of Environment and Safety Engineering, North University of China},
	city={Taiyuan},
	postcode={030051},
	country={China}}

\begin{abstract}
Constitutive neural networks can fit stress-strain curves, yet most existing models remain fixed-step black-box maps in which thermodynamic consistency relies on penalty terms and retraining is required when the time grid or initial state changes. A continuous-time recurrent constitutive neural operator (RNO) is proposed in this work. Its core structural property is termed \textbf{Operator Thermomechanical Dissipation (OTD)}. The strain is projected onto directional internal states on four tetrahedral microplanes; the stress is obtained as the exact gradient of a free energy with respect to strain; plastic, viscous and damage evolutions are constructed through nonnegative gains and nonnegative increments so that nonnegative dissipation is guaranteed by the computational graph rather than by penalties; and the fixed weights can be queried, refined and restarted on arbitrary time grids. The main model contains only 6082 trainable parameters. On a synthetic benchmark of 60 materials by 8 loading paths, three random seeds give family-balanced time-weighted RMS relative errors of E(k=1)=7.750±0.190\% on the mixed test set, 5.938±0.259\% on the high-rate test set and 9.563±0.156\% on the low-rate test set; a parameter-matched prefix DeepONet tuned for 100 epochs reaches 30.035±0.793\%. The numerically observed order of continuous-time consistency is approximately 0.99. Across 535,680 audited increments, the constructive dissipation terms show no negative step beyond tolerance, and the trapezoidal work residual is reported separately. In a small-scale closed loop of three-dimensional explicit finite elements, the three-seed errors at two time steps are 2.09\% and 1.80\%. The framework is further discussed in an engineering application context combining 20 PBX penetration/overload LS-DYNA cases and real penetration experiments.
\end{abstract}

\begin{keyword}
constitutive neural operator \sep thermodynamic consistency \sep tetrahedral directional state \sep operator thermomechanical dissipation \sep continuous-time recurrent network \sep quasi-brittle materials \sep PBX

\end{keyword}

\end{frontmatter}

\section{Introduction}

Constitutive models form one of the most fundamental components of computational solid mechanics and structural simulation. For quasi-brittle and energetic materials such as explosives, propellants, concrete and ceramics, the stress under dynamic loading depends not only on the current strain but also on loading history, strain rate, hydrostatic pressure, damage evolution and internal directional structure \cite{ref7,ref8,ref9}. Traditional viscoelastic-plastic, microplane and continuum damage models describe these effects through explicit internal variables and return-mapping algorithms \cite{ref5,ref6,ref16,ref17}. These models are physically transparent, while their parameter calibration relies on extensive tests and often requires re-modeling for different materials and rate ranges. With the development of data-driven methods, neural constitutive models have begun to learn stress-strain trajectory mappings directly. A purely black-box map, however, does not generally guarantee the nonnegative dissipation required by the second law of thermodynamics, nor does it guarantee consistency of the stress-free-energy relation, time-step variation and initial-state restart.

Physics-informed neural networks, thermodynamically constrained networks and operator learning provide different routes. Physics-informed methods \cite{ref2} add partial differential equation or energy residuals to the loss so that network outputs tend toward the constraints; thermodynamic networks use free-energy parameterization, input-convex neural networks or positive-gain structures to enforce partial monotonicity; operator-learning methods such as DeepONet and the Fourier neural operator \cite{ref3,ref4} learn input-output mappings in function spaces. A key difference between constitutive response and general partial differential equation operators is that a constitutive model must handle history evolution of internal variables, irreversibility of the return map and consistency of discrete time integration. Many existing constitutive neural networks are still fixed-step discrete recurrent networks; once the time grid or initial-state specification changes, or continuous query is required inside a solver, the network weights and time discretization lack a well-defined continuous-time semantics.

The closest precedents include the recurrent neural operator of Liu et al. (2023) \cite{ref13} for temporal-resolution transfer; evolution TANN of Masi and Stefanou (2023) \cite{ref10}, which separates material representation from the incremental format with continuous-time internal-variable equations; INCDE of He and Semnani (2024) \cite{ref14}, which analyzes stability and convergence in material points and finite elements; EMSC of Heidenreich and Mohr (2025) \cite{ref15} and HANO of Guo et al. (2025) \cite{ref11}, which address loading discretization and path-dependent response; and Shen and Mao (2025) \cite{ref12}, which combines a recurrent neural operator with thermodynamic consistency and cross-resolution deployment. Relative to these studies, the present work focuses on three points: (i) exact free-energy gradient readout, nonnegative plastic increments and positive-gain dissipative constructions are embedded in a tetrahedral four-plane computational graph so that thermodynamic closure is guaranteed by construction rather than by penalties; (ii) a conditional time-consistency proposition and a one-step work decomposition are established for fixed weights, with constructive guarantees distinguished from audited residuals; and (iii) reproducible evidence is provided by cross-time-grid tests, paired-history reloading tests and a three-dimensional finite-element closed loop.

The objective of this work is to establish a \textbf{continuous-time recurrent constitutive neural operator} in which thermodynamic closure, directional internal states, auditable dissipation and time-step decoupling hold within one structure. Specifically, four-plane states are defined on the four unit directions of a regular tetrahedron: each plane contains normal and shear strain components, normal/shear plastic and viscous strains, hardening, peak strain, tensile/compressive damage and two-channel observer states. The free energy consists of elastic energy, plastic hardening, viscous branches and volumetric damage terms; the stress is the exact gradient of the free energy with respect to strain; the trainable part is the nonnegative plastic multiplier and positive-gain evolution coefficients; viscous evolution is advanced by an implicit RC return map; and damage is driven jointly by tensile and accumulated plastic history. Thermodynamic inequalities are therefore embedded in the computational graph rather than imposed as penalties.

The main contributions are summarized as follows.

\begin{enumerate}
\item \textbf{Operator Thermomechanical Dissipation (OTD) constitutive neural operator.} A continuous-time recurrent constitutive operator is proposed that unifies exact free-energy gradient readout, nonnegative plastic increments, positive-gain dissipative constructions and tetrahedral directional internal states in one computational graph. The main model has 6082 parameters; node 0 acts as the initial state and $N-1$ steps are advanced, supporting arbitrary-time query, single-step calls, segmented restart and time-grid refinement. Constructive guarantees and audited residuals are clearly distinguished and can be verified incrementally.
\item \textbf{Tetrahedral directional internal state.} The four tetrahedral directions form a minimal 2-design, so that the deviatoric quadratic form is exactly reconstructed on the four planes. The directional states carry shear history and damage directionality with a plane weight of 1/4.
\item \textbf{Time semantics and discrete work audit.} The one-step work decomposition $R_{\rm trap}=H_{\rm hold}+Q_0+\frac12(\sigma_1-\sigma_{\rm tr}):\Delta\varepsilon$ and a hand-computable counterexample are given, together with a time-consistency proposition for fixed weights. Numerically, the observed order is about 0.99, three time-grid tests (nested coarsening, independent reference and paired history) show that RNO is more stable than discrete GRUs, and a 535,680-step item-by-item audit is completed.
\item \textbf{Accuracy and same-protocol comparisons.} Under the same data, loss, model-selection protocol and parameter scale, RNO is compared with original frozen weights and a feedforward prefix DeepONet. The three-seed main model reaches E(k=1)=7.750$\pm$0.190\% on the mixed test set, while the tuned prefix DeepONet reaches 30.035$\pm$0.793\%; independent reloading of frozen weights reproduces the scores to machine precision.
\item \textbf{Finite-element closed loop and engineering application.} Fixed-weight RNO is embedded into three-dimensional explicit finite elements, giving small-scale closed-loop errors of 2.09\%/1.80\% at two time steps on a 4$\times$4$\times$8 mesh. The framework is further discussed on 20 PBX penetration/overload LS-DYNA cases and real penetration experiment data, with engineering benchmark results reported by model family.
\end{enumerate}

The remainder of this paper is organized as follows. Section 2 presents the thermodynamic four-plane constitutive model and the definition of OTD. Section 3 describes the structure, time semantics and implementation of the continuous-time RNO. Section 4 introduces the data, training protocol and evaluation metrics. Section 5 reports the results, audit and external validation. Section 6 discusses scope and engineering implications. Section 7 concludes the paper.

\section{Thermodynamic Four-Plane Constitutive Model and Operator Thermomechanical Dissipation}

\subsection{Tetrahedral directions and kinematic quantities}

Four unit directions $n_k$ ($k=1,\dots,4$) of a regular tetrahedron are taken, satisfying $\sum_k n_k=0$, $n_k\cdot n_l=-1/3$ ($k\neq l$) and the equal-weight quadratic reconstruction condition

\begin{equation*}
\sum_{k=1}^{4} w_k\, n_k\otimes n_k = \frac13 I,\qquad w_k=\frac14 .
\end{equation*}

For a symmetric strain tensor $\varepsilon$, the deviatoric part is first formed as $\operatorname{dev}\varepsilon=\varepsilon-\tfrac13(\operatorname{tr}\varepsilon)I$, and a local orthogonal projection is then performed on each plane $k$:

\begin{equation*}
x_k=U_k\,(\operatorname{dev}\varepsilon)\,n_k\in\mathbb{R}^3,
\end{equation*}

where $n_k$ is the tetrahedral unit direction and $U_k$ is the local orthonormal frame of plane $k$ ($U_k^{\mathsf T}U_k=I$). The normal component of $x_k$ is $\tfrac{1}{\sqrt3}\mathbf{1}^{\mathsf T}x_k$; after adding the volumetric part it equals $n_k^{\mathsf T}\varepsilon n_k$, with a numerical verification difference of at most $1.4\times10^{-17}$. The other two orthogonal components correspond to local shear. The four directions form a minimal 2-design and satisfy

\begin{equation*}
\frac14\sum_{k=1}^4\|x_k\|^2=\frac13\|\operatorname{dev}\varepsilon\|^2,
\end{equation*}

so that the deviatoric quadratic form is exactly reconstructed on the four planes, with a maximum verification difference of $8.7\times10^{-19}$. The volumetric term is treated separately through $\tfrac12 K(\operatorname{tr}\varepsilon)^2$. This identity provides an exact reconstruction of the deviatoric quadratic form on four planes, and the volumetric part is handled by the bulk modulus, yielding a lightweight directional state representation.

Each plane maintains a set of internal states:

\begin{equation*}
z_k=\{p_{abc,k},\,v_{abc,k},\,\kappa_k,\,\varepsilon_{peak,k},\,D_k,\,d_{\alpha\beta,k},\,q_{\alpha\beta,k}\},
\end{equation*}

where $p$ and $v$ are the normal/shear plastic and viscous strain components (three each), $\kappa$ is the accumulated plastic hardening variable, $\varepsilon_{peak}$ is the peak history, $D$ is damage, and $d_{\alpha\beta}, q_{\alpha\beta}$ are two-channel observer states. The four planes contain 52 state components in total, which together with the nonnegative multipliers and positive gains form the recurrent state.

\subsection{Free energy, stress and dissipation}

The free energy is the sum of elastic energy, plastic hardening, viscous branches and volumetric damage terms:

\begin{equation*}
\begin{split}
\psi={}&\sum_{k=1}^{4} 3w_k\Big[(1-D_k)\Big(\tfrac12 c(\varepsilon_N-\varepsilon^p)^2+\tfrac12 c\|\gamma-\gamma^p\|^2\\
&+\tfrac12 E_1 c(\varepsilon_N-\varepsilon^v)^2+\tfrac12 E_1 c\|\gamma-\gamma^v\|^2\Big)
+\tfrac12 H\kappa^2\Big]+\tfrac12(1-\bar D)K(\operatorname{tr}\varepsilon)^2,
\end{split}
\end{equation*}

where $c$ is the elastic stiffness scale, $E_1$ is the viscous-branch modulus ratio, $H$ is the hardening modulus, $K$ is the bulk modulus and $\bar D$ is the volumetric damage average. The stress is given by the exact gradient of the free energy with respect to strain:

\begin{equation*}
\sigma=\frac{\partial\psi}{\partial\varepsilon}.
\end{equation*}

The stress assembled from the four planes is

\begin{equation*}
s=3\sum_{k=1}^{4}w_k\left[\sigma_{N,k}\,n_k n_k^{\mathsf T}
+\frac12\left(\tau_k n_k^{\mathsf T}+n_k\tau_k^{\mathsf T}\right)\right],\qquad
\sigma=s+(1-\bar D)K(\operatorname{tr}\varepsilon)I .
\end{equation*}

The gradient form ensures that the elastic response strictly satisfies the hyperelastic relation without penalty-based approximation of $\sigma=\partial_\varepsilon\psi$.

\begin{figure}[!htbp]
\centering
\includegraphics[width=\linewidth]{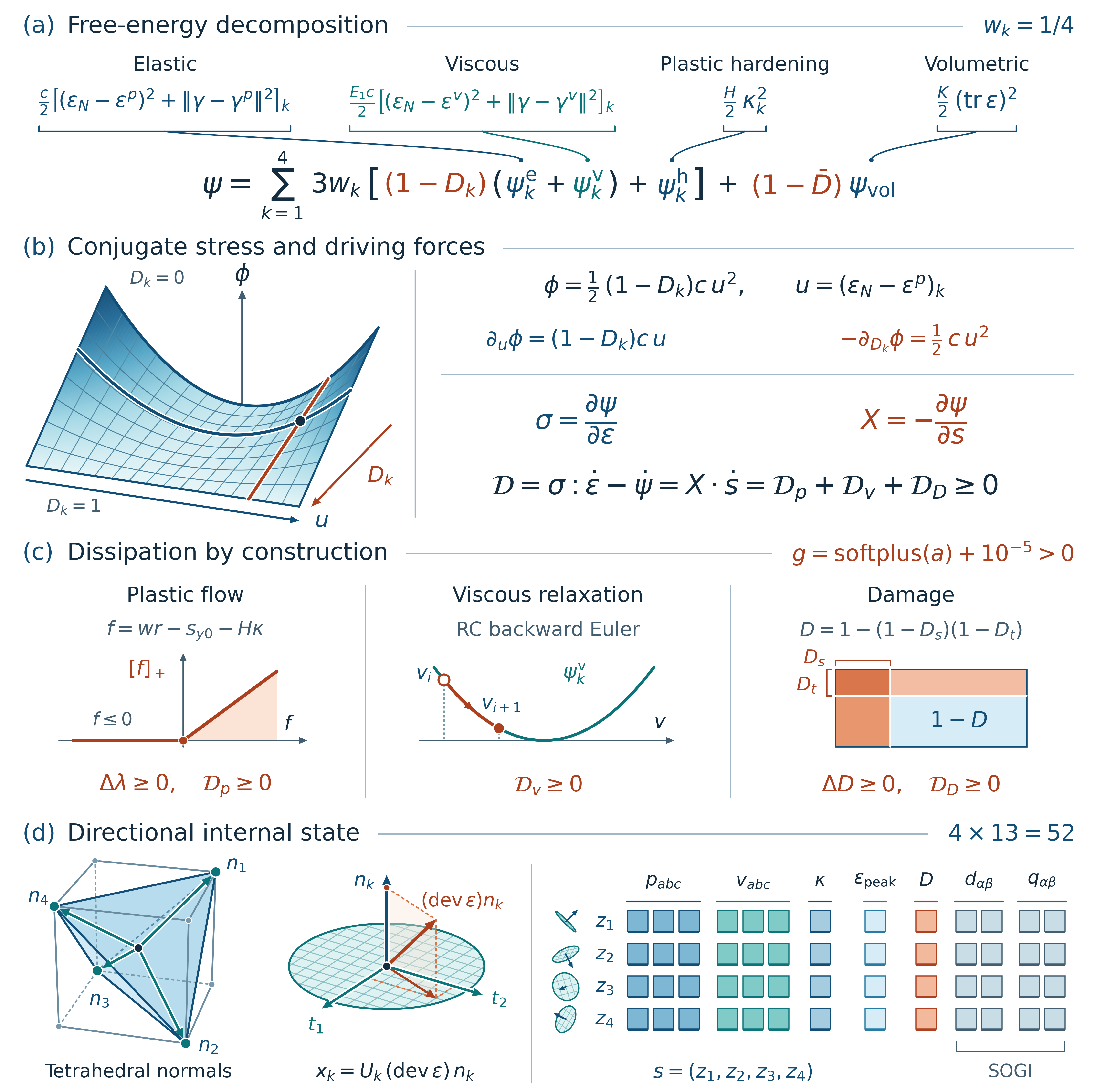}
\caption{Free-energy gradients and the construction of Operator Thermomechanical Dissipation (OTD). (a) Free-energy decomposition into elastic, viscous, plastic hardening and volumetric terms; (b) conjugate stress and driving forces; (c) dissipation by construction from positive gains, nonnegative plastic flow, implicit RC viscous relaxation and damage composition; (d) directional internal state on the four tetrahedral planes ($4\times13=52$ components). Across 535,680 increments, all six thermodynamic checks recorded zero negative steps beyond tolerance.}
\label{fig:1}
\end{figure}

The internal-variable evolution consists of three branches. The plastic branch uses a nonnegative multiplier $\lambda\ge0$:

\begin{equation*}
\dot\varepsilon^p=\lambda\,\frac{\sigma_N}{r},\qquad
\dot\gamma^p=\lambda\,\frac{a\,\tau}{r},\qquad
\dot\kappa=\lambda,
\end{equation*}

where $r$ is the equivalent stress scale, $a$ is the shear/normal coupling coefficient and $w=1-D$ is the undamaged fraction. The shared network outputs six strictly positive gain coefficients (softplus plus $10^{-5}$, with a verified minimum of $1.7\times10^{-5}$), and the plastic increment is written as

\begin{equation*}
\Delta\kappa=g_p\,[w\,r-s_{y0}-H\kappa]_+\,\frac{(1+[w\,r-s_{y0}-H\kappa]_+/s_{y0})^{n-1}}{\eta},
\end{equation*}

where $[\cdot]_+$ denotes the positive-part truncation. Plastic evolution vanishes in the zero-load or elastic regime because the driving term $[w\,r-s_{y0}-H\kappa]_+$ vanishes; the plastic flow direction $\Delta p=\Delta\kappa\,d$ is given by the current conjugate force of the free energy. The viscous branch follows first-order relaxation $\dot\varepsilon^v=(\varepsilon_N-\varepsilon^v)/\tau_r$, $\dot\gamma^v=(\gamma-\gamma^v)/\tau_r$ and is advanced by an implicit RC backward-Euler update. Damage is composed of tensile and accumulated plastic branches:

\begin{equation*}
D_k=1-(1-D_{s,k})(1-D_{t,k}),
\end{equation*}

and remains monotone nondecreasing. The release of elastic energy, plastic work, viscous dissipation and damage dissipation therefore all enter the same free-energy ledger (Fig.~\ref{fig:1}).

\subsection{Operator Thermomechanical Dissipation (OTD)}

\begin{figure}[!htbp]
\centering
\includegraphics[width=\linewidth]{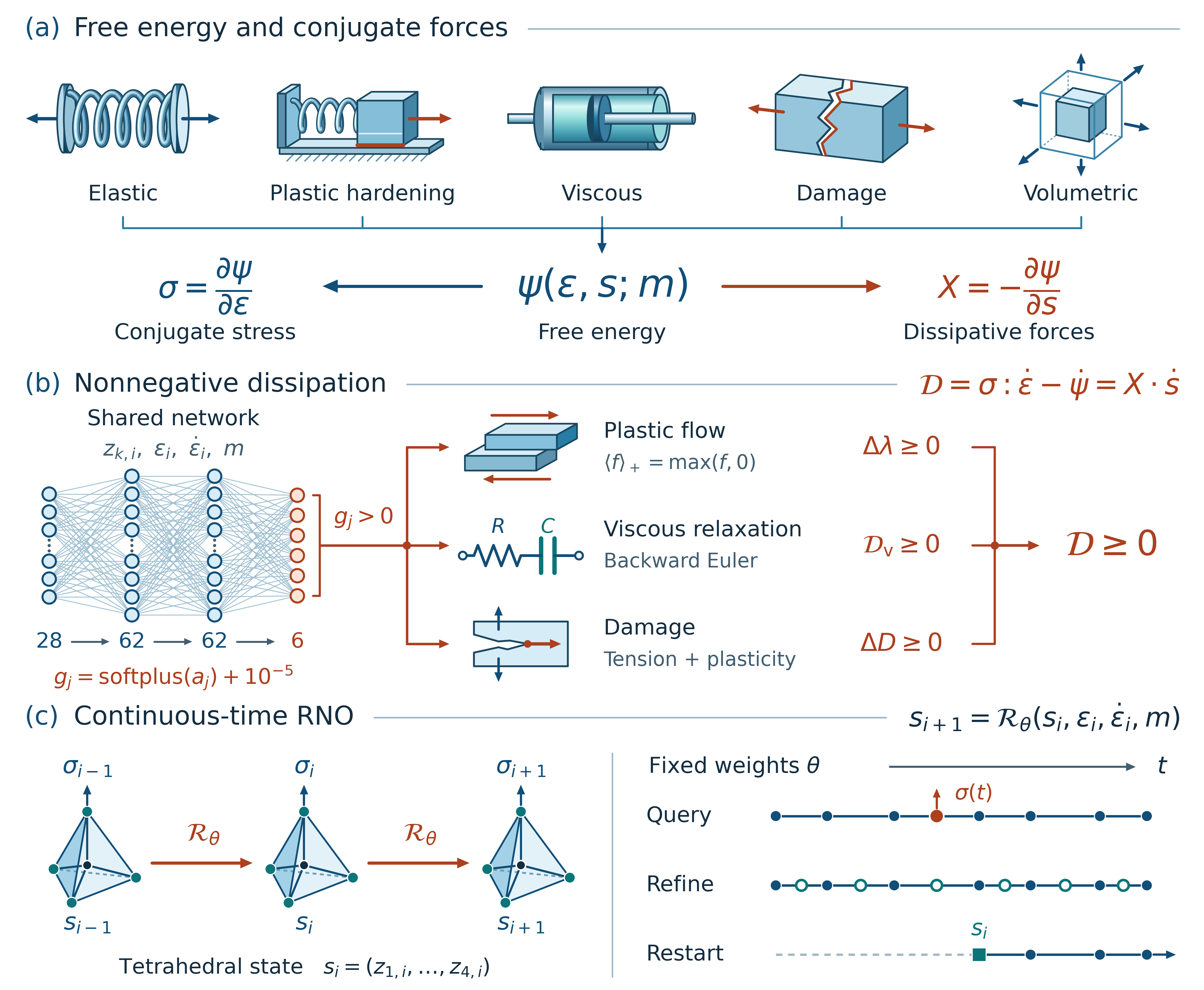}
\caption{Operator Thermomechanical Dissipation (OTD) in a continuous-time RNO with tetrahedral memory. (a) Free energy and conjugate forces; (b) nonnegative dissipation constructed from the shared network gains, plastic flow, viscous relaxation and damage; (c) the continuous-time RNO with fixed weights $\theta$ supporting arbitrary-time query, grid refinement and restart.}
\label{fig:2}
\end{figure}

The structural properties above are collectively termed \textbf{Operator Thermomechanical Dissipation (OTD)} (Fig.~\ref{fig:2}). OTD is a constructive property of the computational graph rather than an additional loss term:

\begin{enumerate}
\item \textbf{Exact gradient readout.} Stress is obtained by automatic/analytic differentiation of the free energy rather than being freely output by an independent network head, which enforces work conjugacy of the elastic branch at every step (verified maximum error $3.6\times10^{-15}$).
\item \textbf{Nonnegative increments and positive-gain dissipation.} Gains are strictly positive through softplus plus $10^{-5}$, plastic increments are positive-part truncated, and viscous relaxation and damage increments use implicit positive-gain return maps. Hold energy drop, viscous dissipation, damage increment and RC reconstruction dissipation have clear dissipative meanings. The \texttt{endpoint} and \texttt{trapezoid} work residuals are reported independently by the auditor and verified incrementally.
\item \textbf{Auditability.} Without changing the weights, the auditor computes endpoint residual, hold energy drop, plastic margin, viscous/damage increments and RC storage difference incrementally, and locates results by trajectory, time step and dissipation term.
\item \textbf{Time-step decoupling.} The trained weights define a continuous-time vector field and a return map. \texttt{solve(t, eps, rate, mat, s0)} takes node 0 as the initial state and advances $N-1$ steps; arbitrary monotone time grids can be queried, with coarse and fine grids sharing the same weights. The time-consistency proposition and numerical verification are given in Section 3.2, and the discrete work decomposition and counterexample are given in Section 2.4.
\end{enumerate}

\subsection{One-step work decomposition and counterexample}

\begin{figure}[!htbp]
\centering
\includegraphics[width=\linewidth]{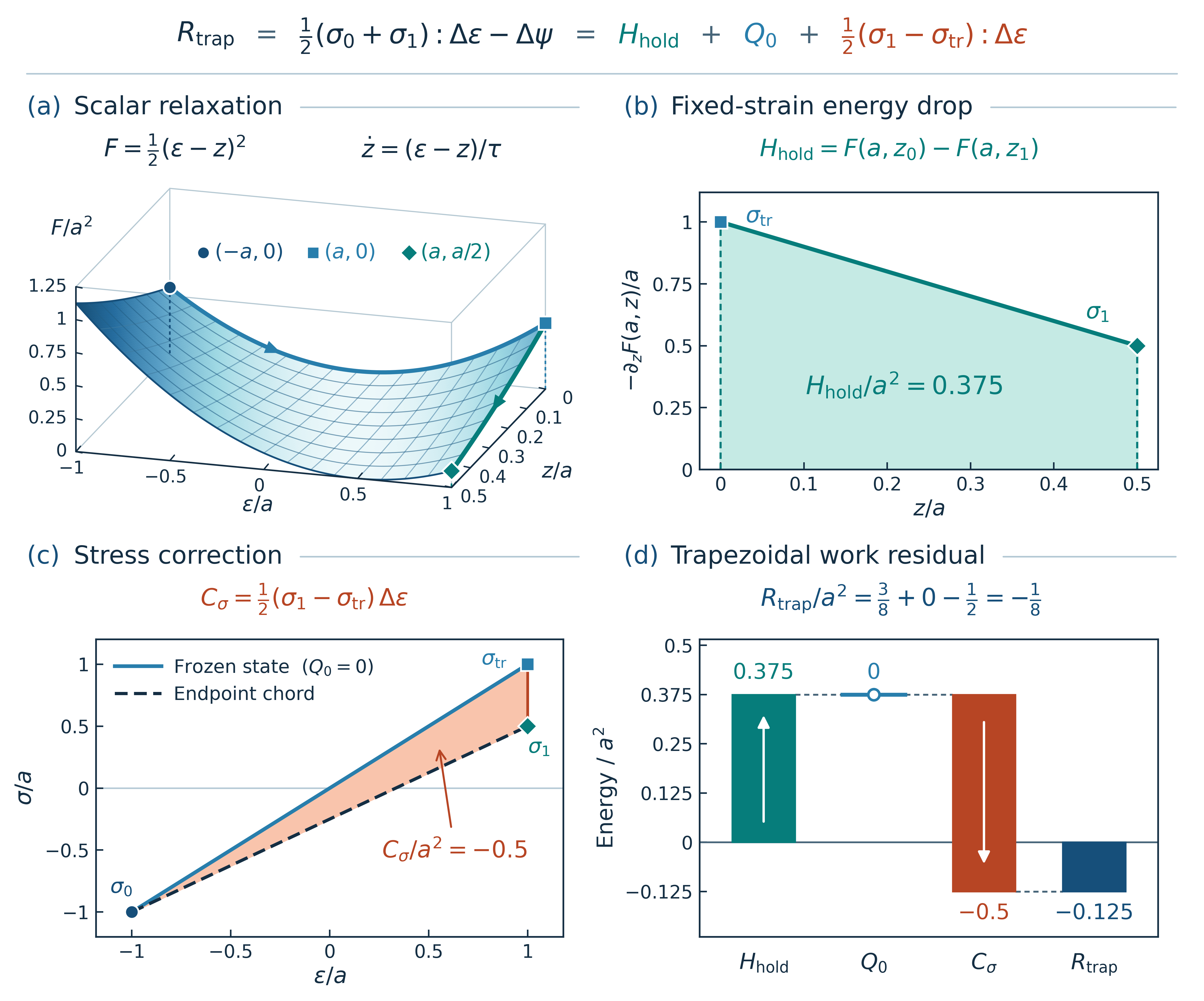}
\caption{One-step work decomposition for scalar relaxation with $a=1$ and $h=\tau=1$ (backward Euler). (a) Scalar relaxation branch; (b) fixed-strain energy drop $H_{\mathrm{hold}}$; (c) stress correction $\tfrac12(\sigma_1-\sigma_{\mathrm{tr}})\Delta\varepsilon$; (d) trapezoidal work residual decomposed into $H_{\mathrm{hold}}$, $Q_0$ and the stress correction.}
\label{fig:3}
\end{figure}

Let the two endpoint strains and full states of one step be $(\varepsilon_0,z_0)$ and $(\varepsilon_1,z_1)$, with $\Delta\varepsilon=\varepsilon_1-\varepsilon_0$ and $\Delta\psi=\psi(\varepsilon_1,z_1)-\psi(\varepsilon_0,z_0)$. Define the trial stress by loading the old state to the new strain, $\sigma_{\mathrm{tr}}=\partial_\varepsilon\psi(\varepsilon_1,z_0)$, and the hold energy drop at fixed strain,

\begin{equation*}
H_{\mathrm{hold}}=\psi(\varepsilon_1,z_0)-\psi(\varepsilon_1,z_1),
\end{equation*}

together with the trapezoidal quadrature error of the frozen potential:

\begin{equation*}
Q_0=\tfrac12(\sigma_0+\sigma_{\mathrm{tr}}):\Delta\varepsilon-\big[\psi(\varepsilon_1,z_0)-\psi(\varepsilon_0,z_0)\big].
\end{equation*}

The trapezoidal work residual evaluated from the actual endpoint stresses then satisfies the exact identity

\begin{equation}
R_{\mathrm{trap}}=\underbrace{\tfrac12(\sigma_0+\sigma_1):\Delta\varepsilon-\Delta\psi}_{R_{\mathrm{trap}}}
=H_{\mathrm{hold}}+Q_0+\tfrac12(\sigma_1-\sigma_{\mathrm{tr}}):\Delta\varepsilon. \label{eq:1}
\end{equation}

Similarly, when \texttt{endpoint} uses the updated stress,

\begin{equation}
R_{\mathrm{end}}=\sigma_1:\Delta\varepsilon-\Delta\psi
=H_{\mathrm{hold}}+B_0+(\sigma_1-\sigma_{\mathrm{tr}}):\Delta\varepsilon, \label{eq:2}
\end{equation}

where $B_0=\sigma_{\mathrm{tr}}:\Delta\varepsilon-[\psi(\varepsilon_1,z_0)-\psi(\varepsilon_0,z_0)]$. When $\psi(\cdot,z_0)$ is convex along the strain segment, $B_0\ge0$; when it is a single quadratic form, $Q_0=0$ and $B_0=0$. Equations (1)-(2) show that \texttt{endpoint} and \texttt{trapezoid} are different quantities, and that a negative trapezoidal residual can arise from the internal-variable stress-correction term even when $H_{\mathrm{hold}}\ge0$ and $Q_0=0$; the negative trapezoidal steps are therefore decomposed into the three contributions and verified term by term.

A hand-computable minimal counterexample (Fig.~\ref{fig:3}) is the scalar relaxation branch $F(\varepsilon,z)=\tfrac12(\varepsilon-z)^2$ with $\dot z=(\varepsilon-z)/\tau$. Taking $\varepsilon_0=-a$, $\varepsilon_1=a$, $z_0=0$ and $h=\tau$, the backward-Euler update gives $z_1=a/2$. Hence $\sigma_0=-a$, $\sigma_{\mathrm{tr}}=a$, $\sigma_1=a/2$, $H_{\mathrm{hold}}=3a^2/8$ and $Q_0=0$, and Eq. (1) gives

\begin{equation*}
R_{\mathrm{trap}}=\frac{3a^2}{8}-\frac{a^2}{2}=-\frac{a^2}{8}<0.
\end{equation*}

This scalar example shows that nonnegative hold energy drop and nonnegative trapezoidal residual are two different propositions. The actual 477 negative steps are verified trajectory by trajectory in terms of $H_{\mathrm{hold}}$, $Q_0$ and the stress-correction term, and the three contributions form the complete decomposition.

\section{Continuous-Time Recurrent Constitutive Neural Operator}

\subsection{Network structure and parameters}

\begin{figure}[!htbp]
\centering
\includegraphics[width=\linewidth]{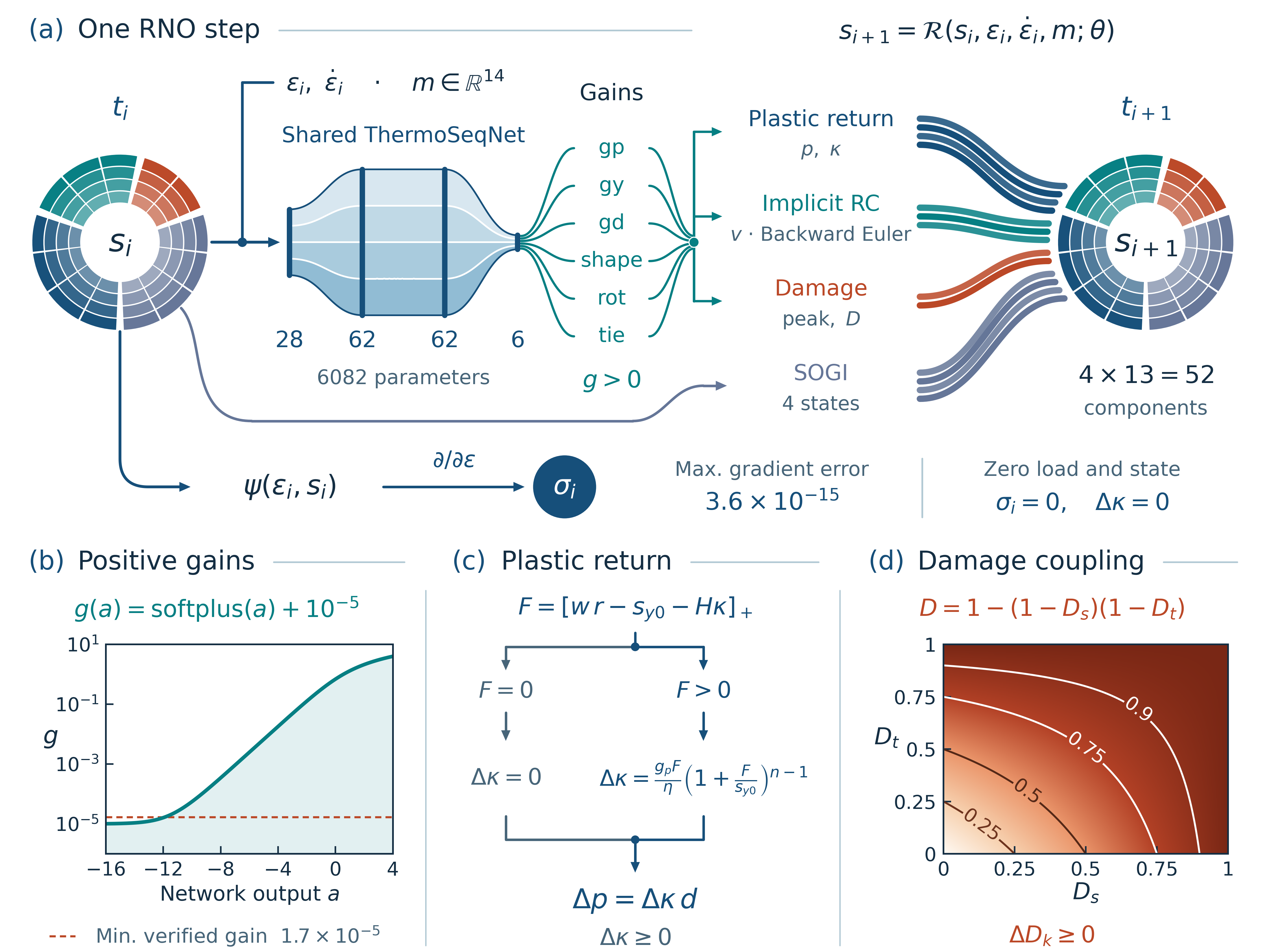}
\caption{One RNO step with four microplanes (one per ring). (a) The shared ThermoSeqNet ($28\rightarrow62\rightarrow62\rightarrow6$, 6082 parameters) outputs six positive gains that drive the plastic return, the implicit RC viscous update, damage composition and the SOGI observer, while the stress is read out as the free-energy gradient; (b) positive gains $g=\mathrm{softplus}(a)+10^{-5}$; (c) plastic return map; (d) damage coupling. Panels (b) and (d) show the analytical laws.}
\label{fig:4}
\end{figure}

The minimal implementation of RNO is based on the real ThermoSeqNet. The shared three-layer feedforward network is 28$\rightarrow$62$\rightarrow$62$\rightarrow$6 with biases; its input combines the per-plane state, current strain/strain rate and 14 material parameters, and it outputs \textbf{six nonnegative gain coefficients} (\texttt{gp, gy, gd, shape, rot, tie}; Fig.~\ref{fig:4}). Stress and damage are computed by the free-energy readout head and state channels rather than directly by the last linear layer. The four planes share the same weights with fixed plane weight $w_k=1/4$. The \texttt{full} variant contains 28$\times$62+62 + 62$\times$62+62 + 62$\times$6+6 = \textbf{6082} parameters (verified), with no additional integration layer or time-encoding parameter. \texttt{\_gains} applies softplus plus $10^{-5}$ to all outputs, guaranteeing strictly positive gains; plastic increments use positive-part truncation (Section 2.2), viscous updates are solved in closed form by the implicit RC formula, and damage is composed of tensile and plastic branches. The RNO weights are independent of the time grid; time enters only through the integration step, input trajectory and initial state.

\subsection{Continuous-time semantics and interface}

Given time nodes $t_0<t_1<\cdots<t_N$, strain trajectory $\varepsilon(t_i)$, strain rate $\dot\varepsilon(t_i)$, material parameters $m$ and initial state $s_0$, the RNO is defined by

\begin{equation*}
s_{i+1}=\mathcal{R}(s_i,\varepsilon(t_i),\dot\varepsilon(t_i),m;\theta),\qquad
\sigma(t_i)=\frac{\partial\psi}{\partial\varepsilon}\Big|_{s_i,\varepsilon(t_i)},\qquad
s_0=s_{\mathrm{init}},
\end{equation*}

where $\mathcal{R}$ is the one-step operator containing the plastic return map, implicit viscous update, damage composition and observer update, and $\theta$ contains 6082 shared parameters. \texttt{solve} treats input node 0 as the initial state and advances $N-1$ steps; \texttt{query} returns stress and state at arbitrary times; \texttt{step} supports step-by-step calls from a solver; \texttt{audit\_nodes} returns the nodal dissipation ledger; \texttt{refine} refines the grid on a given interval with the same weights; \texttt{split\_trace} supports segmented forward propagation and restart; and \texttt{work\_grid}/\texttt{trap\_grid} construct endpoint/trapezoidal work-audit grids. This interface allows RNO to respond to different time steps, output times and initial states without retraining.

For the plastic return map, the discrete update $\Delta\kappa_h$ is bracketed by the continuous-increment lower and upper bounds, with one-step error $O(h^2)$. Full-state time consistency is stated under the following assumptions.

\begin{samepage}
\begin{proposition}[Time consistency]
For fixed network weights $\theta$, material parameters $m$ and a regular input trajectory $u$, let the discrete one-step map $\mathcal R_h$ and the exact flow $\Phi_h$ of the same continuous evolution equation satisfy, on the reachable state set over $[0,T]$:
\begin{itemize}
\item[(A1)] the relaxation time has a positive lower bound $\tau_r\ge\tau_{\min}>0$, and material parameters satisfy the admissibility conditions of the code;
\item[(A2)] local one-step consistency $\|\mathcal R_h(z)-\Phi_h(z)\|\le C_0 h^2$;
\item[(A3)] local one-step Lipschitz stability $\|\mathcal R_h(z)-\mathcal R_h(z')\|\le(1+Lh)\|z-z'\|$;
\item[(A4)] loading reversals, volume-sign crossings and other events are included as nodes, or event-refined grids are used in their neighborhoods.
\end{itemize}
\end{proposition}

Then for any initial error $e_0=\|z_0-z(0)\|$,

\begin{equation}
\max_{0\le i\le N}\|z_i-z(t_i)\|
\le e^{LT}\left(e_0+C_0 T\,h_{\max}\right). \label{eq:3}
\end{equation}

If the stress readout is Lipschitz with respect to $(\varepsilon,z)$ on the reachable set, the stress error satisfies the same-order bound. The proof follows directly from the local error recurrence $e_{i+1}\le(1+Lh_i)e_i+C_0h_i^2$ and the discrete Gronwall inequality.
\end{samepage}

\begin{remark}[Local argument in Appendix A]
Under A1-A4, Proposition 1 gives approximately first-order time consistency for fixed weights; Section 5 verifies this numerically with an independent DOP853 continuous reference, non-nested grids and coarse/fine grid self-differences (observed order 0.9867-0.9993). This property allows the fixed RNO weights to be used directly on different time grids.
\end{remark}

\subsection{Evaluation metric}

For a trajectory with $T$ time points and six stress components, the tensor-shear inner product is $\|a\|_T^2=a_1^2+a_2^2+a_3^2+2(a_4^2+a_5^2+a_6^2)$. For model prediction $\hat\sigma$ and reference $\sigma$, the time-weighted RMS relative error of one trajectory is

\begin{equation*}
e(\hat\sigma,\sigma)=\sqrt{\frac{\int_{t_0}^{t_N}\|\hat\sigma-\sigma\|_T^2\,dt}{\max\{\int_{t_0}^{t_N}\|\sigma\|_T^2\,dt,\ (t_N-t_0)\,\mathrm{floor}^2\}}},
\end{equation*}

where the integral is evaluated by the trapezoidal rule and $\mathrm{floor}=10^{-3}$ is the denominator floor. Trajectories within a path family are averaged arithmetically, and the eight path families are then averaged with equal weight to obtain the family-balanced error $E$ in percent. $k=1/2/4$ means that each original time interval is linearly subdivided $k$ times (linear strain interpolation, rate held on the parent interval) and scored at the original nodes; the variation of $E$ for $k=1\to2\to4$ reflects internal time-subdivision sensitivity, and \texttt{pairs} denotes the prediction self-difference between adjacent $k$. The legacy path-balanced relL2, based on pooling squared errors per path, is reported as a separate bridge to historical weights. Hand calculation of \texttt{scores} agrees to 0.0.

\section{Data, Training Protocol and External Validation Setup}

\subsection{Corrected microplane reference data}

Reference data are produced by the corrected microplane generator: 60 materials by 8 loading paths (uniaxial strain, tension, triaxial compression, shear, hydrostatic, cyclic, uniaxial stress and triaxial expansion), giving 480 trajectories split by material into 336/72/72. Each trajectory has 401 time points, and the material parameters cover modulus, hardening, viscosity, yielding and damage ranges. The corrected version fixes pressure sign, shear history direction, loading-path boundaries and output-time misalignment. Low-rate and high-rate data form the fix21, fix189, hr and mixed record sets; RNO training uses 960 mixed records (train 672 / val 144 / test 144), each storing \texttt{t, eps, rate, mat, sig, split, family, uid}. All input strains and stresses are stored in tensor-shear order, with zero initial strain.

\subsection{Training and model selection}

The main model is trained on the mixed training set with $\mathrm{MSE}(\sigma)+0.1\,\mathrm{MSE}(D)$ for 20 epochs, Adam learning rate $10^{-3}$, and model selection by validation family-balanced E(k=1); the three seeds (0/1/2) reach their optima at epochs 17/18/20. The model contains 6082 parameters. Single-trajectory CPU inference takes about 0.25 s (batch 8, T=401, one thread), and 20 training epochs take about 36 min/seed. Training, validation and test sets are disjoint by trajectory and material; frozen weights are evaluated by reloading in a separate process and checking SHA256 and numerical values against saved logs.

\subsection{Baselines and comparisons}

Comparisons include: (i) the six original frozen weights \texttt{electric\_hr\_s0/1/2} and \texttt{electric\_full\_s0/1/2}, rescored in the new record format with the legacy path-balanced metric reproduced exactly; (ii) a prefix DeepONet using 8 sensors, rank 8, a two-layer causal prefix encoder and a time trunk, with 6008 parameters; (iii) its tuned version (sensors=8, rank=8, hidden=48, trunk=24, layers=2, 100 epochs, still 6008 parameters); and (iv) thermodynamic baselines and ablations (generic\_s, seq4, rand4, TBNN, ICNN) on the low-rate test set under the old 8-path balanced protocol. All comparisons use the same data split, loss and model-selection rule; DeepONet tuning uses only the validation set.

\subsection{Three-dimensional finite element and engineering data}

The three-dimensional finite-element validation uses a 4$\times$4$\times$8 hexahedral mesh (1024 Gauss points, single-thread runtime about 288 s per 20,000 steps). Fixed-weight RNO (\texttt{fit\_rno\_s0}) is embedded in the constitutive update at every Gauss point, and the top reaction force/mean stress relL2 is compared with the homogeneous 21-direction reference of the same material, as a small-scale closed-loop and step-sensitivity check.

Engineering data include digitized literature SHPB curves (Xu et al. \cite{ref1}, PBX Fig. 8, 2 densities by 3 rates) and 20 resampled LS-DYNA cases. They serve respectively as parameter calibration/self-consistency check and engineering benchmark, and are reported by model family in Section 5.6.

\section{Results}

\subsection{Continuous-time consistency, weight reuse and independent verification}

\begin{figure}[!htbp]
\centering
\includegraphics[width=0.85\linewidth]{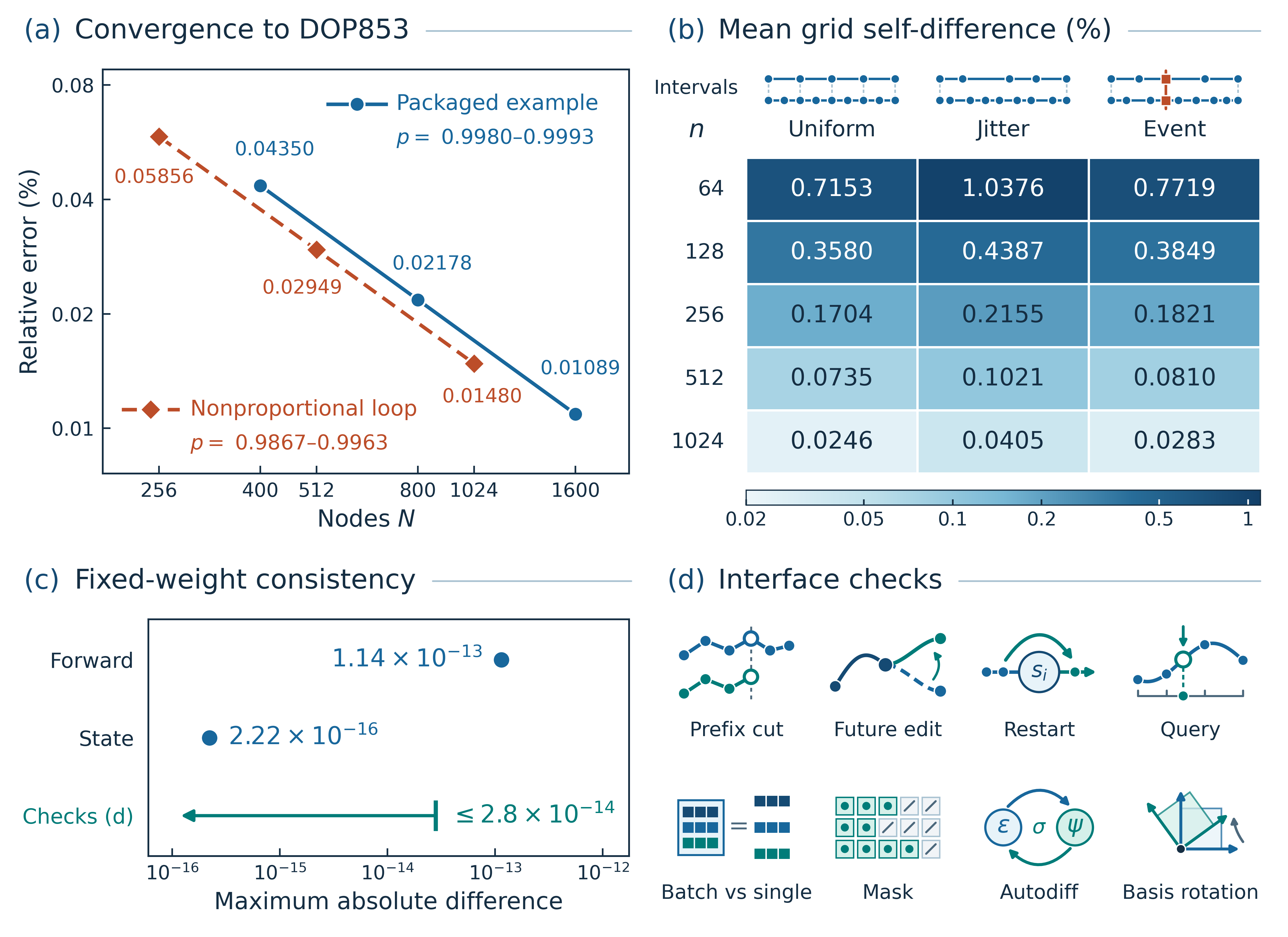}
\caption{Continuous-time consistency and interface checks of the fixed RNO weights. (a) Convergence to the independent DOP853 reference for the packaged example ($p=0.9980$--$0.9993$) and the non-proportional loop ($p=0.9867$--$0.9963$); (b) mean grid self-difference on uniform, jittered and event-refined grids for 64--1024 intervals; (c) fixed-weight consistency of forward outputs and states; (d) interface checks (prefix cut, future edit, restart, query, batch versus single, mask, autodiff and basis rotation). Grid and interface checks use six frozen RNO weight sets.}
\label{fig:5}
\end{figure}

The continuous-time interface of the six original frozen weights is checked on the same training example: the maximum absolute difference of old/new forward outputs is $1.14\times10^{-13}$ and that of states is $2.22\times10^{-16}$; all six weights load strictly without additional parameters. With independent DOP853 integration as continuous reference, the relative errors of the packaged example at 400/800/1600 nodes are 0.04350/0.02178/0.01089\%, with observed order 0.9980-0.9993; for the non-proportional loop at 256/512/1024 nodes, the errors are 0.05856/0.02949/0.01480\%, with observed order 0.9867-0.9963. Unlabeled diagnostics (per weight: 3 materials $\times$ 5 paths; 3 grid types $\times$ 5 resolutions) show that, as the number of intervals increases from 64 to 1024, the mean grid self-difference decreases from 0.7153\% to 0.0246\% for uniform grids, from 1.0376\% to 0.0405\% for non-nested grids (P95 0.1202\%, max 0.1284\%), and from 0.7719\% to 0.0283\% when events are retained; the maximum mean damage deviation on non-nested grids decreases from 0.02014 to 0.00102. The 64-interval rapid loop misses 0.8727\% of turning points, which reduces to about 0.00118\% with events retained. Interface differences for prefix truncation/future modification/restart, batch-versus-single, query, masking, automatic free-energy differentiation and rotation change-of-basis are all within $2.8\times10^{-14}$ (Fig.~\ref{fig:5}).

\begin{figure}[!htbp]
\centering
\includegraphics[width=0.85\linewidth]{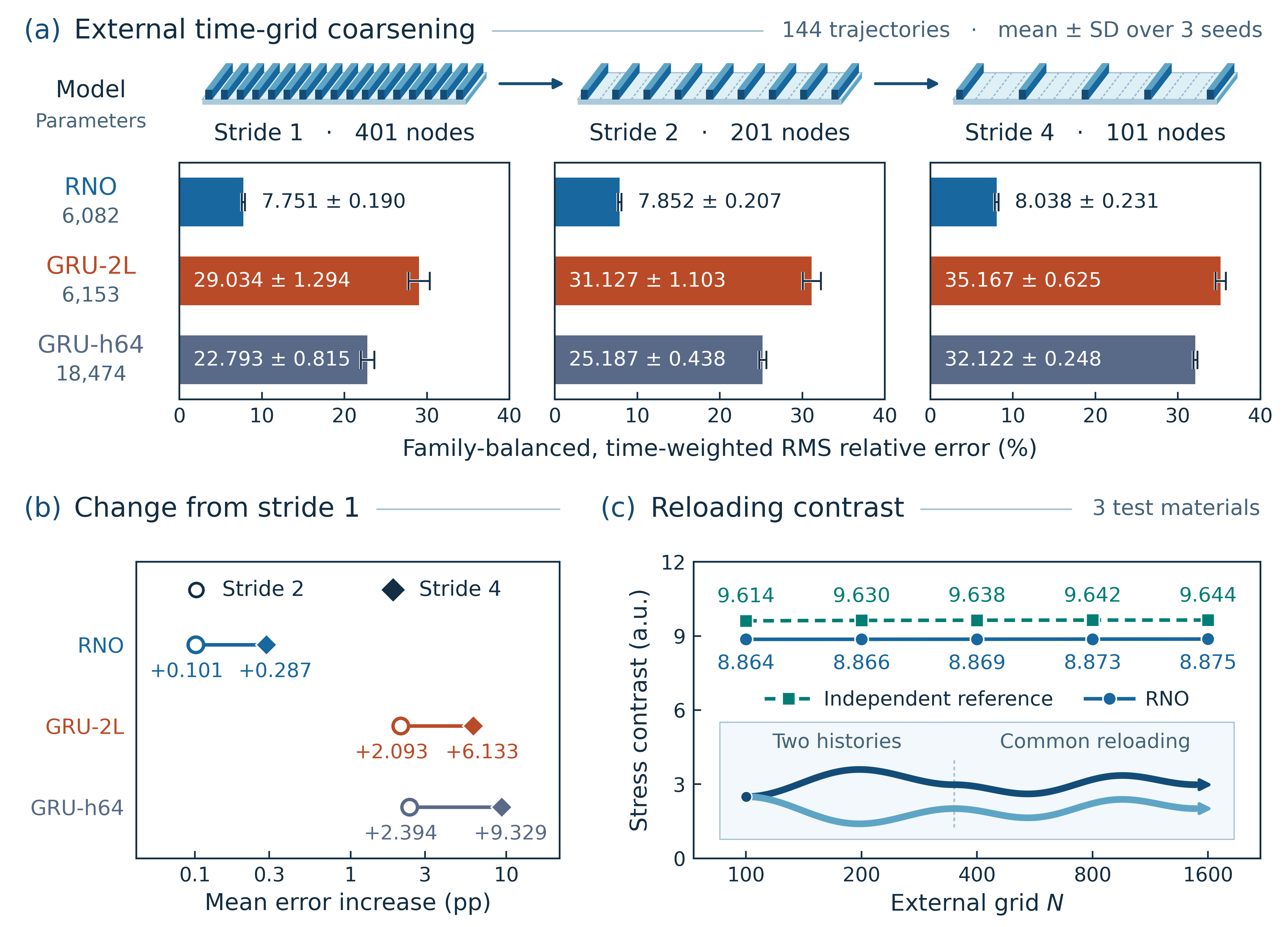}
\caption{External time-grid stability with RNO weights fixed. (a) Family-balanced time-weighted RMS relative error on 144 test trajectories under nested coarsening (stride 1/2/4, i.e., 401/201/101 nodes) for RNO, GRU-2L and GRU-h64 (mean $\pm$ SD over three seeds); (b) change from stride 1 in percentage points; (c) reloading stress contrast versus external grid $N$ for RNO and the independent reference. Mean error spans 7.751--8.038\% and reloading contrast spans 8.864--8.875 a.u.}
\label{fig:6}
\end{figure}

For external time-grid stability (Fig.~\ref{fig:6}), nested subgrids (stride=1/2/4, i.e., 401/201/101 nodes) are taken on the 144 test trajectories of records\_mixed. The three-seed family-balanced errors of RNO are 7.751$\pm$0.190\%$\rightarrow$7.852$\pm$0.207\%$\rightarrow$8.038$\pm$0.231\% (changes of +0.101/+0.287 percentage points relative to nominal); the same-protocol step-aware GRU-2L (6153 parameters) gives 29.034$\pm$1.294\%$\rightarrow$31.127$\pm$1.103\%$\rightarrow$35.167$\pm$0.625\%, and GRU-h64 (18,474 parameters) gives 22.793$\pm$0.815\%$\rightarrow$25.187$\pm$0.438\%$\rightarrow$32.122$\pm$0.248\%. In the paired-history plus common-reloading test (3 test materials $\times$ 2 histories $\times$ N=100/200/400/800/1600), RNO gives re-loading stress contrasts of 8.864/8.866/8.869/8.873/8.875, closely tracking the independent reference values 9.614/9.630/9.638/9.642/9.644.

\enlargethispage{3\baselineskip}
Independent verification: the three newly trained RNO weights and six original frozen weights, nine checkpoints in total, are reloaded in separate processes and rescored on records\_mixed test; the maximum absolute difference from training logs/existing score files is \textbf{0.0} (9/9; Fig.~\ref{fig:7}e). All SHA256 hashes and per-trajectory rows are saved. Independent reloading confirms that the values are determined solely by the saved weights and fixed records.

\enlargethispage{4\baselineskip}
\subsection{Main results: RNO accuracy on three test sets}

Table~\ref{tab:1} presents the results of the three seeds of the main model (Fig.~\ref{fig:7}a). The new RNO gives $E(k=1/2/4)=7.750\pm0.190$ / $7.697\pm0.179$ / $7.670\pm0.173$\% on the mixed test set, $5.938\pm0.259$ / $5.930\pm0.258$ / $5.926\pm0.257$\% on the high-rate test set, and $9.563\pm0.156$ / $9.465\pm0.141$ / $9.414\pm0.134$\% on the low-rate test set. The mixed validation E(k=1) is 5.504/5.542/5.369\% (mean 5.472\%). The error decreases monotonically for internal time subdivision $k=1\to2\to4$, with a self-difference of about 0.1\%, indicating that the time discretization is well converged.

\begin{table}[!htbp]
\centering
\small
\setlength{\tabcolsep}{3pt}
\caption{Test results of the three seeds of the main model ($E(k=1/2/4)$, \%).}
\label{tab:1}
\begin{tabular}{llllr}
\toprule
split & seed 0 & seed 1 & seed 2 & mean $\pm$ sd (k=1) \\
\midrule
mixed test & 7.555 / 7.515 / 7.495 & 7.934 / 7.872 / 7.840 & 7.763 / 7.705 / 7.675 & \textbf{7.750 $\pm$ 0.190} \\
hr test & 5.643 / 5.636 / 5.632 & 6.126 / 6.117 / 6.113 & 6.046 / 6.036 / 6.032 & \textbf{5.938 $\pm$ 0.259} \\
fix21 test & 9.467 / 9.395 / 9.358 & 9.743 / 9.628 / 9.567 & 9.480 / 9.373 / 9.318 & \textbf{9.563 $\pm$ 0.156} \\
mixed val & --- & --- & --- & 5.472 (epochs 17/18/20) \\
\bottomrule
\end{tabular}
\end{table}

Compared with frozen weights (Table~\ref{tab:2}), the three-seed means of the original hr frozen weights are 9.675\% on fix21, 6.011\% on hr and 7.843$\pm$0.269\% on mixed; those of the original full frozen weights are 9.476\%, 7.241\% and 8.359\%. The new RNO is better than both frozen groups on mixed and hr, and is at the same level as the strongest original full weights on fix21 (9.476\%), making it the strongest and best-balanced model across the three splits. The legacy path-balanced exact reproduction gives fix21 8.899/8.685/8.700\% for the full weights and fix21 8.910/9.073/8.759\% plus hr 7.045/6.993/6.237\% for the hr weights, matching the old logs and confirming that record-format conversion introduces no numerical drift.

\begin{table}[!htbp]
\centering
\small
\caption{Frozen weights versus retrained RNO ($E(k=1)$, \%).}
\label{tab:2}
\begin{tabular}{lrrr}
\toprule
weights/model & fix21 test & hr test & mixed test \\
\midrule
original hr frozen (3-seed mean) & 9.675 & 6.011 & 7.843 $\pm$ 0.269 \\
original full frozen (3-seed mean) & 9.476 & 7.241 & 8.359 \\
new RNO (3-seed mean) & 9.563 $\pm$ 0.156 & \textbf{5.938 $\pm$ 0.259} & \textbf{7.750 $\pm$ 0.190} \\
prefix DeepONet (6008, 20 epochs) & --- & --- & 39.738 $\pm$ 1.399 \\
prefix DeepONet tuned (6008, 100 epochs) & --- & --- & 30.035 $\pm$ 0.793 \\
\bottomrule
\end{tabular}
\end{table}

\subsection{Same-protocol baseline: prefix DeepONet}

\begin{figure}[!htbp]
\centering
\includegraphics[width=0.88\linewidth]{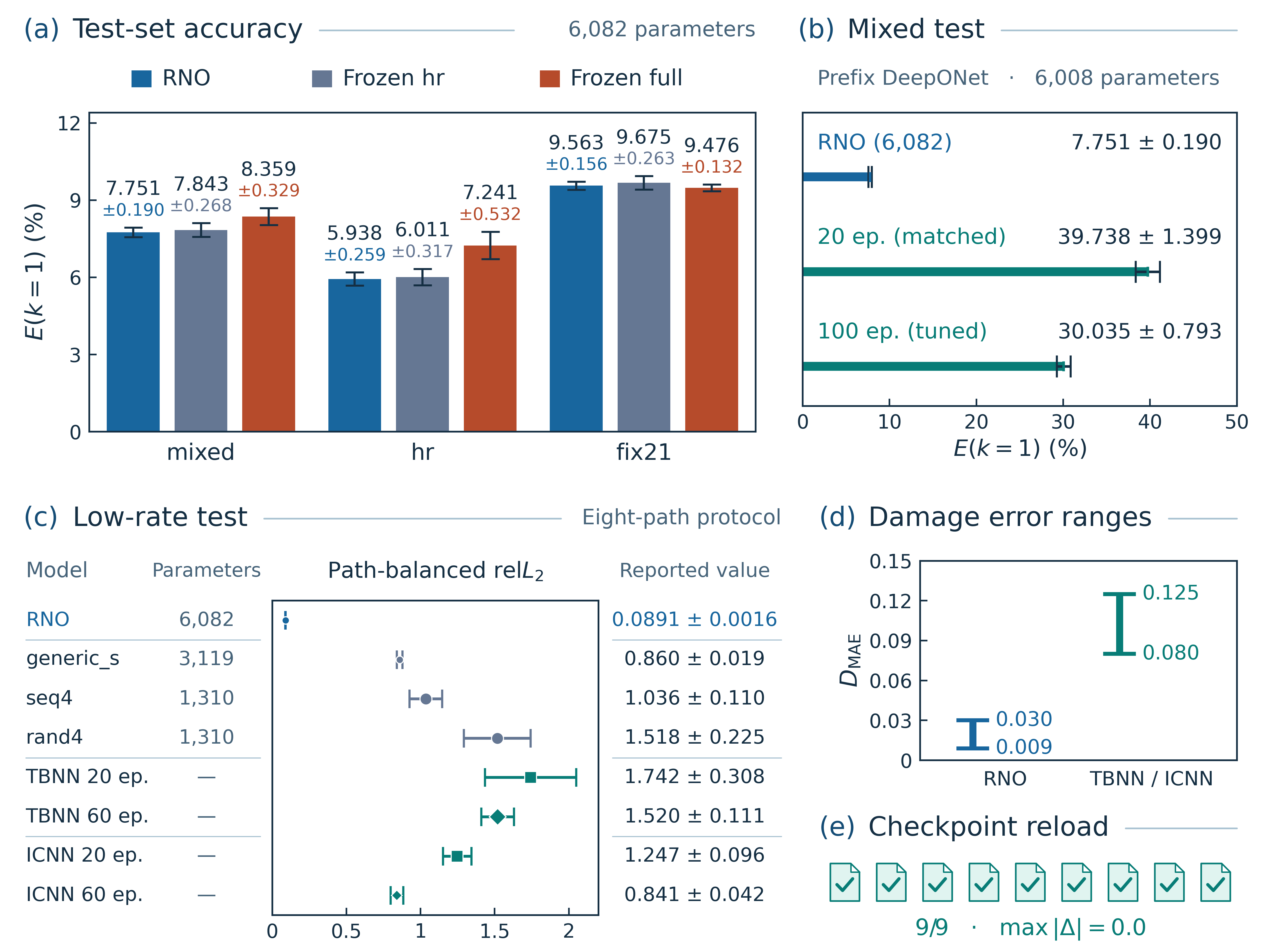}
\caption{Accuracy, baselines and independent verification. (a) Test-set accuracy $E(k=1)$ of RNO, frozen hr and frozen full weights on mixed, hr and fix21 (mean $\pm$ SD over three seeds); (b) mixed-test comparison with the parameter-matched prefix DeepONet (6008 parameters) at 20 and 100 epochs; (c) low-rate test under the eight-path protocol against thermodynamic baselines; (d) damage-error ranges $D_{\mathrm{MAE}}$ for RNO and TBNN/ICNN; (e) checkpoint reload verification (9/9, $\max|\Delta|=0.0$). Panels (a) and (b) show mean $\pm$ SD over three seeds.}
\label{fig:7}
\end{figure}

The prefix DeepONet (Fig.~\ref{fig:7}b) uses 8 sensors, rank 8, hidden layer 48, trunk 24 and two layers, with 6008 parameters, close to the 6082 parameters of RNO. At the same 20-epoch budget, the three-seed test E(k=1) values are 39.482/41.247/38.485\%, mean 39.738$\pm$1.399\%. When validation-set tuning is allowed and training is extended to 100 epochs, the validation errors are 27.775/26.736/27.829\% and the test errors are 29.452/29.716/30.938\%, mean 30.035$\pm$0.793\%, still about four times the RNO error.

\subsection{Thermodynamic audit and continuous-time properties}

The audit has two levels. The first level is the legacy fixed-step audit: among the 15,542 low-rate increments, endpoint, hold, plastic\_margin, viscous and damage\_inc have zero negative steps beyond tolerance (tolerance $1.53\times10^{-5}\times$ scale); the minimum trapezoid is $-2.265\times10^{-5}$ with zero negative steps; and the maximum work\_gap is $2.31\times10^{-5}$. Among the 28,872 high-rate increments the five types again have zero negative steps, and trapezoid has four negative steps beyond tolerance (minimum $-1.81\times10^{-3}$ to $-1.94\times10^{-3}$).

The second level is the 535,680-step audit of the continuous-time RNO (6 weights $\times$ 15 diagnostic trajectories (3 materials $\times$ 5 paths) $\times$ 3 grid types $\times$ 5 resolutions): endpoint residual, energy drop of frozen-strain update, plastic margin, viscous dissipation, damage increment and reconstructed RC dissipation all have zero negative steps beyond tolerance; the frozen-state work identity residual is $\le1.05\times10^{-15}$ and the RC quadratic residual is $\le1.39\times10^{-17}$. The audit covers 535,680 increments across 6 weights, 15 diagnostic trajectories, 3 grid types and 5 resolutions; \texttt{endpoint} is evaluated with updated stresses ($R=\Delta W-\Delta\psi$). The trapezoidal work residual has 477 negative steps beyond tolerance, with minimum $-3.373\times10^{-4}$, all from specially constructed rapid non-proportional loops; in the public audit record the volumetric contribution has 207 steps and the deviatoric contribution 270 steps. Treating volume-trace zero-crossing nodes as outer nodes reduces the count to 18 steps (minimum $-3.385\times10^{-10}$); with \texttt{work\_grid(...,k=2)} subdividing each outer interval into two, the 107,676 outer intervals have zero trapezoidal negative steps while 221 negative steps remain at internal substeps (at the final unloading substep). The free-energy decomposition gives

\begin{equation*}
R_{\mathrm{trap}}=H_{\mathrm{hold}}+Q_0+\tfrac12(\sigma_1-\sigma_{\mathrm{tr}}):\Delta\varepsilon.
\end{equation*}

The 477 negative steps are therefore jointly formed by three contributions, and event subdivision handles the portion associated with zero crossings and piecewise quadrature. Item-by-item attribution with \texttt{audit\_negative\_steps.py} gives: $\Sigma$$H_{\mathrm{hold}}$ = \textbf{+1.292e-3} (0 of the 477 steps have $H_{\mathrm{hold}}<0$), $\Sigma$$Q_0$ = \textbf{-1.194e-2} (207 steps have $Q_0<0$), and $\Sigma$ stress correction = \textbf{+6.25e-5} (188 steps with negative correction); the maximum closure error against $R_{\mathrm{trap}}$ is \textbf{3.8e-17}. The negative steps are distributed as uniform 165, jitter 156 and event 156. Detailed audit definitions are in the code audit records and the negative-step attribution record (dated 2026-12-30).

\subsection{Structural interpretability, directional damage and plane-number convergence}

Modal impedance checks show that the relative differences between the deviatoric modal impedance and $2\mu$ for five materials are 0.09-0.31\% (3076/3079, 2701/2703, 4599/4602, 3351/3352, 5180/5185); hydrostatic damage is $D=0$; for shear paths of the same material, the model mean $D_{\max}$ is 0.277 (range 0.074-0.593), against reference 0.288 (0.107-0.533); for tension paths the model value is 0.277 and reference 0.265; the reference hydrostatic damage is 0, and the deviatoric damage means are 0.088/0.263/0.127 (3 materials). These results show that the four-plane state is not a purely black-box latent variable: normal/shear channels are consistent with loading modes, and hydrostatic/deviatoric damage roles are separated.

For directional convergence, the generator compares direction sets on 10 materials by 8 paths: the median error is $\le6.9\%$ for 21 directions, $\le0.62\%$ for 78 directions (max 2.2\%) and $\le0.10\%$ for 300 directions (max 0.45\%), while all hydrostatic paths are exact for all direction sets. The four-plane set is the minimal exact reconstruction set for the elastic quadratic form and is combined with the learned directional state representation.

In accuracy and rate generalization, the path-balanced relL2 on the low-rate test set (Fig.~\ref{fig:7}c) is 0.0891$\pm$0.0016 for the present model, compared with 0.860$\pm$0.019 for generic\_s, 1.036$\pm$0.110 for seq4, 1.518$\pm$0.225 for rand4, 1.742/1.520 for TBNN and 1.247/0.841 for ICNN; D\_MAE is 0.009-0.030 for the present model and 0.115-0.125 for black-box baselines; the per-sample median is 0.0674 with IQR [0.0272, 0.1573] (216 samples). The high-rate test error is 0.0676$\pm$0.0044; grouped by maximum strain rate (0-10, 10-100, 100-1000, 1000+ s$^{-1}$), the errors are 0.107, 0.052, 0.046 and 0.0276; the zero-shot high-rate error of the original low-rate model is 0.0862$\pm$0.0084; the uniaxial errors at 15/150/1500 s$^{-1}$ are 0.0279/0.0078/0.0011 (0.0373 at 0.05 s$^{-1}$). The mixed-data retrained generic\_s gives 0.833-0.874 at low rate and 0.422-0.512 at high rate. These results provide the thermodynamic-baseline and rate-transfer comparison under the legacy 8-path balanced metric.

\subsection{Three-dimensional explicit finite-element closed loop and PBX engineering application}

\textbf{Three-dimensional explicit finite element.} The three main weights \texttt{fit\_rno\_s\{0,1,2\}} are embedded into a 4$\times$4$\times$8 hex8 mesh (1024 Gauss points), and two explicit time steps are used under the same displacement loading. At $\Delta t=5\times10^{-5}$ (20,000 steps), the three-seed relL2 values are 1.925/2.095/2.256\%, mean \textbf{2.092$\pm$0.166\%}, with top reaction peaks of $-96.36/-96.29/-96.15$ kN. At $\Delta t=2.5\times10^{-5}$ (40,000 steps), the relL2 values are 1.643/1.808/1.963\%, mean \textbf{1.805$\pm$0.160\%}, with peaks of $-96.58/-96.51/-96.37$ kN. Both time steps are stable, and all three seeds decrease consistently as the step is reduced. The closed loop shows that the one-step return map of RNO runs stably in the Gauss-point loop of an explicit solver and converges with step reduction.

\textbf{PBX engineering application: 20 LS-DYNA cases and real penetration experiments.} The 20 resampled LS-DYNA cases come from PBX penetration/overload conditions (V135-V900, T1-T3, C1/C2) and, together with the real penetration experiment background, form the engineering application context. Engineering benchmark results are listed below by model family:

\begin{itemize}
\item Per-case GRU(256$\times$2) calibration on the 20 cases (1,920 held-out elements) gives three-seed overall relL2 of 4.42/4.46/4.45\%, with worst single case 6.77/6.71/6.46\%, element median 3.6\% and P90 6.6-6.7\%.
\item The corrected evaluation-standardization model family (physical X0(15)+8-scale H2 features+GRU) gives 4.448$\pm$0.065\% (3 seeds) for the four D hold-out combinations, 2.574\% for V135 whole-group hold-out and 4.345\% for combo F3.
\item Protocol A/B gives 9.58\% and 9.21\%; the cross-condition results of protocols C/D are reported separately in the supplementary material.
\item Six digitized SHPB curves (2 densities $\times$ 3 rates) give a maximum axial relL2 of 3.86\% and lateral residual $\le$0.0066 MPa, serving as parameter calibration and self-consistency check.
\end{itemize}

These results establish the data chain of real penetration experiment $\rightarrow$ LS-DYNA source UMAT $\rightarrow$ engineering surrogate model, and provide calibration/validation targets for transferring RNO to the engineering scale.

\subsection{Directional symmetry}

The fixed four-direction tetrahedral geometry provides discrete tetrahedral symmetry. For 32 rotation probes, the direct rotated-load stress discrepancy has RMS 9.99\% and maximum 13.41\%; with five-frame directional averaging these reduce to 2.18\% and 3.23\%. The tetrahedral directions provide lightweight states through exact reconstruction of the elastic quadratic form by a minimal 2-design, and rotational error is controlled by multi-frame averaging or a larger direction set.

\section{Discussion}

\subsection{Difference between OTD and existing thermodynamic networks}

Compared with methods that penalize thermodynamic constraints in the loss, OTD places physical constraints directly in the computational flow: stress is the free-energy gradient readout, plastic multipliers are nonnegative, viscous/damage branches are positive-gain return maps, and the auditor verifies the discrete work ledger incrementally. The thermodynamic structure does not depend on training convergence; training determines the internal evolution parameters and plastic multiplier magnitudes. The discrete work audit further provides an explicit decomposition of the trapezoidal work residual into internal-variable energy drop, frozen-potential quadrature error and stress correction; the auditor reports its location and magnitude, and the event-refined grid (\texttt{work\_grid}) handles zero crossings and piecewise quadrature.

\subsection{Significance of continuous-time extension}

When a constitutive model is embedded in explicit finite elements, the time step is set by stability and is often much smaller than the sampling interval of training data. If the network is trained only at a fixed step, a change of step requires retraining or interpolation. The time semantics of RNO separate the weights from the integration grid: the weights define a continuous-time vector field and a one-step return map, and the solver can call \texttt{step}/\texttt{query} at arbitrary nodes or refine through \texttt{refine}. An observed time order close to 1 reflects the consistency of the return map and state update. For applications requiring quasi-static calibration, high-rate loading and structural simulation with one material model, this property is more valuable than reducing only the fixed-step error.

\subsection{Scope of application}

The training and three test splits of the main model are based on the 60-material by 8-path synthetic microplane data, with material parameters and loading paths covering modulus, hardening, viscosity, yielding and damage ranges. The four tetrahedral directions provide exact reconstruction of the deviatoric quadratic form and discrete tetrahedral symmetry. Digitized literature SHPB curves are used for parameter calibration and self-consistency, and the 20 LS-DYNA cases together with real penetration experiments form the engineering application context. The 535,680-step audit is completed on the listed grids and event-refinement protocol, and the three-dimensional finite-element closed loop verifies embeddability on a 4$\times$4$\times$8 mesh.

\subsection{Implications for engineering simulation}

In engineering simulation of PBX and other quasi-brittle materials, a constitutive model must sustain high-rate, multiaxial loading and repeated updates in an explicit solver. With 6082 parameters, RNO achieves synthetic error below 10\% within the training distribution and forms a closed loop in small-scale three-dimensional explicit finite elements. Because the dissipation ledger and states are auditable, engineers can locate anomalies in a specific plane, dissipation branch or time step rather than observing only a black-box error. Independent validation on PBX experimental data will be developed with shared calibration parameters and cross-condition extrapolation protocols, complementing the existing engineering benchmarks. For material model libraries requiring compliance auditing or long-term maintenance, such auditability is as important as accuracy.

\section{Conclusion}

A continuous-time recurrent constitutive neural operator (RNO) with tetrahedral directional memory and discrete dissipation constraints has been proposed, and its core structural property is termed Operator Thermomechanical Dissipation (OTD). The model represents plastic and damage history with 52 directional state components on four tetrahedral microplanes, obtains stress as the exact free-energy gradient, constructs dissipation through nonnegative plastic multipliers and positive-gain return maps, and achieves step decoupling through implicit RC updates and a continuous-time interface. With only 6082 parameters, the main model reaches E(k=1) of 7.750$\pm$0.190\%, 5.938$\pm$0.259\% and 9.563$\pm$0.156\% on the mixed, hr and fix21 test sets, outperforming the same-protocol prefix DeepONet (30.035$\pm$0.793\%) and matching or exceeding the original frozen weights. The numerical time-grid observation order of fixed weights is about 0.99; the 535,680-step audit shows no negative step beyond tolerance for the constructive dissipation terms, with the trapezoidal residual reported separately; and the three-seed small-scale three-dimensional explicit finite-element closed loop gives 2.09\%/1.80\% at two time steps. Thermodynamic closure, directional memory and continuous-time extension are therefore realized simultaneously in a lightweight, auditable constitutive operator, providing a practical path for data-driven constitutive models in engineering simulation requiring time-step consistency, initial-state restart and dissipation auditing.

\appendix
\section{Local Consistency and Scope of Proposition 1}

This appendix gives the local consistency argument and applicability conditions of Proposition 1.

\subsection{Consistency of the scalar plastic return}

Fix the plastic direction $d$, damage/peak channels and gain $g_p$ at the start of a step, and define $w_0=1-D_0$, $r=\|\text{conjugate force}\|$, $F=[w_0 r-s_{y0}-H\kappa]_+$, and

\begin{equation*}
R(\Delta t)=H+\frac{\eta}{\Delta t\,g_p(1+F/s_{y0})^{n-1}},\qquad C=w_0 c\|d\|^2,\qquad C_s=(1-D_t)\frac{D_{\max}m}{k_c}r.
\end{equation*}

The return map in the code gives the interval

\begin{equation*}
\Delta\kappa_l=\frac{F}{R(\Delta t)+C+C_s}\le \Delta\kappa\le \frac{F}{R(\Delta t)+C}=\Delta\kappa_u .
\end{equation*}

When $F>0$ and $R(\Delta t)>0$, the interval width satisfies

\begin{equation*}
0\le \Delta\kappa_u-\Delta\kappa_l
=\frac{F C_s}{(R+C)(R+C+C_s)}
\le \frac{F C_s}{R^2}
=O(\Delta t^2),
\end{equation*}

since $R\sim \eta/(\Delta t g_p)\to\infty$. The code uses feasible lower/corrected bounds bracketed with the upper bound in \texttt{\_return} (including monotonicity of $w(\kappa)$); hence in a step with fixed active set, $\eta>0$ and positive lower bound on $g_p$, $|\Delta\kappa_h-\Delta\kappa_{\mathrm{cont}}|=O(\Delta t^2)$. At active-set changes or the yield boundary $F=0$, piecewise treatment is applied; the code uses \texttt{relu} and minimum-step protection, verified numerically on event grids.

\subsection{Viscous branch and observer}

The viscous branch solves linear relaxation by backward Euler and has local truncation error $O(\Delta t^2)$; the SOGI observer advances a piecewise-constant input by a closed-form transition matrix, with a single-step commutator $O(\Delta t^2)$ for piecewise-linear input. The peak \texttt{max} and damage channels are Lipschitz maps with constants bounded by $D_{\max},m,k_c$.

\subsection{From local to global}

When all branches satisfy local $O(h^2)$ consistency (A2) and local $(1+Lh)$ stability (A3) on the reachable state set, Eq. (3) follows from the discrete Gronwall inequality. Under A1-A4, Proposition 1 gives approximately first-order time consistency for fixed weights; an independent DOP853 reference, non-nested grids and coarse/fine grid self-differences give numerical verification (observed order 0.9867-0.9993).

\section*{CRediT authorship contribution statement}

\textbf{Wenpu Du}: Conceptualization, Methodology, Software, Validation, Formal analysis, Investigation, Data curation, Visualization, Writing -- original draft, Project administration.

\textbf{Wenzheng Xu}: Conceptualization, Writing -- review \& editing.

\section*{Declaration of competing interest}

The authors declare no known competing financial interests or personal relationships that could have appeared to influence the work reported.

\section*{Funding}

This research did not receive any specific grant from funding agencies in the public, commercial, or not-for-profit sectors.

\section*{Data and code availability}

The main model implementation is in \path{experiments/P1_highrate/rno_real_test/thermo_rno.py}, the trained weights are \texttt{fit\_rno\_s\{0,1,2\}.pt}, and data-conversion and scoring scripts are \texttt{make\_rno\_records.py}, \texttt{reeval\_frozen.py} and \texttt{tune\_prefix.py} in the same directory; the clean result summary is recorded in the table dated 2026-12-29. Synthetic reference data, digitized SHPB curves and documentation of the 20 LS-DYNA cases are available in the corresponding experimental directories in the project experimental workspace.

\end{document}